\pdfoutput=1
\documentclass[pdflatex,sn-mathphys-num]{sn-jnl}
\usepackage{graphicx}
\graphicspath{{figures/}}
\usepackage{amsmath,amssymb,amsfonts}
\usepackage{xcolor}
\usepackage{microtype}
\usepackage{booktabs,tabularx}
\usepackage{float}
\usepackage{placeins}
\floatstyle{ruled}
\newfloat{algorithm}{p}{loa}
\floatname{algorithm}{Algorithm}
\makeatletter
\renewcommand{\addressfont}{\reset@font\fontsize{9bp}{10bp}\selectfont\titraggedcenter}
\makeatother

\let\SEEKOriginalEmail\email
\renewcommand{\email}[1]{\SEEKOriginalEmail{\textcolor{black}{#1}}}

\hypersetup{hidelinks}

\begin{document}
\title[Symbolic equation discovery from sparse observations]{Learning symbolic Koopman representations to discover governing equations from sparse observations}
\author[1,7]{\fnm{Zhexuan} \sur{Zeng}}

	\author[2,3,7]{\fnm{Dongming} \sur{Xie}}

	\author[2]{\fnm{Ruoying} \sur{Yan}}

	\author[2]{\fnm{Kaiqi} \sur{Fang}}

	\author[4]{\fnm{Yiming} \sur{Meng}}

	\author[5]{\fnm{Ruijuan} \sur{Chen}}

	\author[2]{\fnm{Pengyuan} \sur{Ran}}

	\author[2]{\fnm{Jiahao} \sur{Shi}}

	\author[2]{\fnm{Xiaoxiao} \sur{Lu}}

	\author[6]{\fnm{Jun} \sur{Liu}}

	\author[1]{\fnm{Han} \sur{Ding}}

	\author*[2]{\fnm{Ye} \sur{Yuan}\email{yye@hust.edu.cn}}

	\affil[1]{\orgdiv{School of Mechanical Science and Engineering}, \orgname{Huazhong University of Science and Technology}, \orgaddress{\street{1037 Luoyu Road}, \city{Wuhan}, \state{Hubei}, \country{China}}}

	\affil*[2]{\orgdiv{School of Artificial Intelligence and Automation}, \orgname{Huazhong University of Science and Technology}, \orgaddress{\street{1037 Luoyu Road}, \city{Wuhan}, \state{Hubei}, \country{China}}}

	\affil[3]{\orgname{Shanghai Innovation Institute}, \orgaddress{\street{699 Huafa Road}, \city{Shanghai}, \country{China}}}

	\affil[4]{\orgdiv{Artificial Intelligence Thrust}, \orgname{Hong Kong University of Science and Technology (Guangzhou)}, \orgaddress{\street{1 Duxue Rd}, \city{Nansha}, \state{Guangzhou}, \country{China}}}

	\affil[5]{\orgdiv{School of Mathematics and Statistics}, \orgname{Wuhan Textile University}}

	\affil[6]{\orgdiv{Department of Applied Mathematics}, \orgname{University of Waterloo}, \orgaddress{\street{200 University Ave W}, \city{Waterloo}, \state{ON}, \country{Canada}}}

    \affil[7]{These authors contributed equally to this work}

\abstract{Sparse measurements record states at separated times, whereas governing
equations specify instantaneous rates of change. Recovering these rates can
introduce spurious terms or biased coefficients, compromising mechanistic
interpretation and prediction. Here we introduce SEEK (Symbolic Equation
Extraction via Koopman operators), which constructs rich symbolic
representations of sampled evolution and extracts sparse equations from their
estimated Koopman generators. Auxiliary functions may represent evolution
without entering the recovered equation, whose agreement with observed
increments guides representation selection and expansion alongside propagation
accuracy and complexity, and then integral and trajectory fitting refine
retained equations. SEEK achieves lower median vector-field errors than
baselines on canonical systems and the diverse MDBench, where it also leads in
complete-system recoveries. Experimental recordings support accurate
prediction and physical-quantity estimation. Coupled power systems and a
50-dimensional hematopoietic surrogate extend to higher-dimensional dynamics.
These results establish equation-informed representation search as a practical route to interpretable continuous-time modeling from sparse measurements.}

	\enlargethispage{1\baselineskip}
	\maketitle

\enlargethispage{4pt}
\clearpage
\section{Introduction}
Data-driven discovery of governing equations connects observed dynamics to interpretable models that support prediction and scientific understanding. Inferring both the functional structure and coefficients of these equations from sparsely sampled measurements remains challenging~\cite{song2024towards}. Sparse temporal sampling arises across ecology~\cite{colwell2021spatial,zhang2024global}, epidemiology~\cite{kaniadakis2020kappa,kharazmi2021identifiability,ye2025integrating}, neuroscience~\cite{zhou2025revealing,banerjee2023network} and biochemical reactions~\cite{howlett2023autocatalysis,pu2024thermal,alagna2025deep}, where acquisition constraints, restricted observation windows or destructive measurement procedures can limit temporal resolution. Under such sparse sampling, translating discrete state changes into continuous-time dynamics becomes unreliable, allowing sampling-induced error to corrupt the terms and coefficients of inferred equations, which obscures the underlying mechanisms and degrades out-of-sample prediction. Reliable equation discovery, the general task of inferring governing
equations from data, must therefore recover the laws governing state evolution even when dense measurements are unavailable.

The difficulty originates in the gap between discrete-time measurements and continuous-time governing equations. Measurements provide states at discrete times, while continuous states are related by the accumulated evolution over each sampling interval. Even a simple equation can therefore generate a finite-time flow map involving functions absent from the equation itself. When sampling sufficiently resolves the dynamics and measurement noise is controlled, numerical derivatives can provide useful approximations to instantaneous rates. Such estimates commonly serve as fitting targets in equation discovery. Symbolic regression constructs expressions from elementary operations~\cite{bongard2007automated,schmidt2009distilling,cranmer2023interpretable,ruan2025discovering,sun2023symbolic,sahoo2018learning,kim2020integration}, whereas sparse regression selects active terms from a prescribed function library~\cite{pan2015sparse,brunton2016discovering,champion2019unified}, with extensions to partial differential equations~\cite{rudy2017data} and the joint discovery of coordinates and governing laws~\cite{champion2019data}. At larger sampling intervals, derivative approximation errors can become significant. When the equation structure is also unknown, fitting these targets can introduce spurious terms or shift coefficients, turning approximation error into an apparent feature of the governing law. Merely increasing the flexibility of the candidate expressions cannot correct such a biased target and instead gives the model more capacity to fit the sampling-induced error, motivating methods that identify equations directly from finite-time evolution.

Weak formulations and direct integration provide alternatives that avoid
fitting numerical state derivatives. The former multiply the governing
equation by known test functions and integrate over time, whereby integration
by parts transfers differentiation from the measured states to those test
functions~\cite{messenger2021weak}. Unknown equation terms and coefficients are then identified through integral constraints. This reduces sensitivity to pointwise derivative errors but still requires numerical quadrature of candidate functions evaluated at the observations. When sampling is too coarse for the test functions to capture the key features of the dynamics within their support windows, the quadrature underlying these integral constraints becomes inaccurate and biases
coefficient estimates and term selection. Direct integration instead generates intermediate states from a candidate equation and compares its predicted evolution with the observations~\cite{goyal2022runge}. This supports discovery of unknown structures, but couples the search over terms and coefficients to repeated dynamical calculations. These routes motivate a complementary strategy in which sampled transitions first generate equation proposals, and integral or trajectory fitting is subsequently applied to promising candidates.

Each sampled state pair records how the system evolves over one observation
interval, and so determines how any function of those states changes across
it. Koopman-based identification works with these state functions, called
observables, and uses a single linear operator acting on them to describe their
propagation across intervals. Its continuous-time generator encodes instantaneous dynamics and can be used to reconstruct the governing vector field without numerical state derivatives~\cite{mauroy2019koopman}. This connection provides a route from measured transitions to candidate continuous-time laws. In practice, however, the operator is fitted in a finite observable space, so that a generator estimated from this approximation need not recover the true vector field, making the choice of observable functions itself part of the identification problem.

EDMD and dictionary-learning methods provide ways to specify or adapt observable spaces~\cite{williams2015data,li2017extended,lusch_deep_2018}. For example, Tabish et al. use gradient-based optimization to adjust parameters of explicit basis functions, adapting the dictionary while retaining its interpretability~\cite{tabish2025dictionary}. For generator-based equation recovery, an additional issue arises. Even an observable space that contains the true equation terms can lack the functions required to represent how its own observables evolve, and although enriching such a space improves finite-time propagation, the fitted operator remains a finite-dimensional projection whose estimated generator can still bias the extracted equation. This motivates selecting symbolic representations according to the continuous-time laws they yield, with propagation accuracy contributing as one component of the selection.

Here we introduce SEEK (Symbolic Equation Extraction via Koopman operators), a framework that searches symbolic observable spaces for continuous-time equation recovery. Its design links the two roles exposed above: functions are constructed to represent sampled evolution, while the sparse equation extracted from each representation helps determine which functions to retain or construct next. SEEK composes observables from state coordinates, constants and elementary operations, estimates a Koopman operator from sampled state pairs and extracts a vector-field proposal from its approximate generator. Auxiliary observables may support propagation while having zero coefficients in that field. The recovered equation is then assessed against observed state increments, alongside multistep operator propagation and symbolic complexity. These assessments guide representation selection and further construction. Integral and trajectory fitting refine retained laws, with structural changes and coefficient updates governed by validation comparisons. This feedback couples symbolic representation search to equation recovery without numerical state derivatives or a prescribed problem-specific function library.

We evaluate these choices through complementary tests. Across four canonical systems, SEEK's error lead over competing methods grows
with the sampling interval, reaching roughly eleven orders of magnitude at the
largest interval. For the 63 MDBench systems, it recovers more than twice as
many complete equations as any competitor on clean data, and keeps equations
compact across dimensions and noise levels. Recovered equations
from four experimental recordings estimate physical quantities within a few
percent and give the most accurate trajectories in nearly every setting.
Coupled power systems from 6 to 20 states maintain strong performance, with
SEEK most accurate across nearly all dimension and interval settings and about
three orders of magnitude lower in error at the widest interval of the largest
system. Finally, a 50-dimensional cell-dynamics surrogate extends symbolic
approximation to high dimensions, with over four-fifths of recovered
directions still following the developmental progression from only a handful
of observations.
\section{Results}\label{sec2}
\subsection{Recovering sparse laws from finite-time evolution}
\label{sec:seek-representation-recovery}

\begin{figure}[!tbp]
	\centering
	\includegraphics[width=0.99\linewidth]{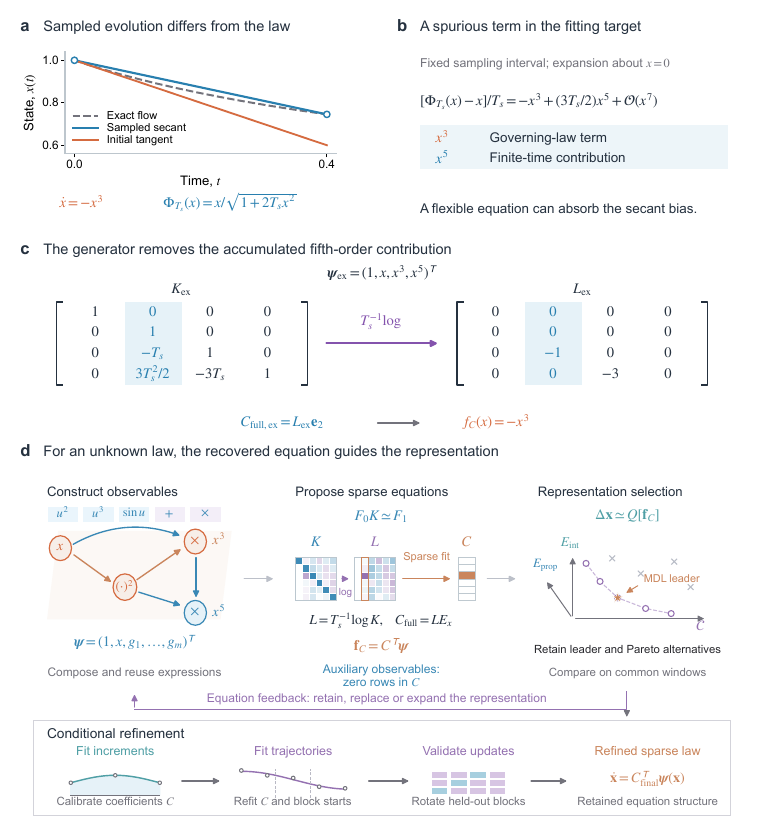}
\caption[SEEK separates evolution representation from equation structure]{%
\textbf{SEEK separates evolution representation from equation structure.}
\textbf{a}, Exact flow of the dimensionless cubic system from $x(0)=1$. The sampled secant differs from the initial tangent.
\textbf{b}, At fixed $T_s$, the local secant expansion contains $x^5$, although the instantaneous law contains only $x^3$. This contribution can be mistaken for an equation term.
\textbf{c}, The explicit Taylor matrices $K_{\mathrm{ex}}$ and $L_{\mathrm{ex}}$ use $\boldsymbol\psi_{\mathrm{ex}}=(1,x,x^3,x^5)^{\mathsf T}$. Highlighted state-coordinate columns show that the matrix logarithm cancels the fifth-order contribution. The matrices describe the local expansion through degree five, not a fitted SEEK run or an invariant finite polynomial space.
\textbf{d}, Schematic search cycle. Shared expressions construct observable spaces; endpoint fitting and generator sparsification propose equations. Equation consistency $E_{\mathrm{int}}$, propagation error $E_{\mathrm{prop}}$ and symbolic complexity $\mathcal C$ guide representation selection and expansion; $Q$ denotes numerical quadrature. In the three-objective Pareto sketch, open circles denote retained candidates, grey crosses rejected candidates and the star the MDL leader. Retained equations undergo conditional integral and trajectory refinement, with updates assessed by validation (Methods; Algorithm~\ref{alg:seek}). The small matrices and sketches are schematic.}
\label{fig:seek-story}
\end{figure}

Given sparsely sampled trajectories of an autonomous system $\dot{\mathbf x}=\mathbf f(\mathbf x)$, we seek the unknown functional structure and coefficients of $\mathbf f$. The observations describe finite-time evolution, whose functional structure can differ from that of the continuous-time law. Consider the dimensionless example
\begin{equation}
	\dot{x}=-x^3,
	\qquad
	\Phi_{T_s}(x)=\frac{x}{\sqrt{1+2T_sx^2}},
	\quad T_s>0.
	\label{eq:cubic-flow}
\end{equation}
Its single cubic term generates a non-polynomial flow (Fig.~\ref{fig:seek-story}a).

When numerical derivative estimates are used as fitting targets~\cite{brunton2016discovering}, this difference can lead to an incorrect equation structure. To expose the mechanism without taking $T_s\to0$, fix $T_s$ and expand about $x=0$:
\begin{equation}
	\frac{\Phi_{T_s}(x)-x}{T_s}
	=-x^3+\frac{3}{2}T_s x^5+\mathcal O(x^7).
	\label{eq:secant-bias}
\end{equation}
The difference quotient contains a fifth-order term absent from the governing law. Fitting $x^3$ alone can bias its coefficient, whereas allowing $x^5$ can improve the fit while introducing a spurious equation term (Fig.~\ref{fig:seek-story}b). The error arises from interpreting finite-time accumulation as instantaneous dynamics. Recovering the continuous law therefore requires separating these accumulated contributions from the dynamics that generate them.

Koopman identification makes this connection through the evolution operator and its generator, written $\mathcal K_{T_s}=e^{T_s\mathcal L}$, with $\mathcal Lx_j=f_j$~\cite{mauroy2019koopman}. For the cubic example, the conversion can be calculated explicitly. Let $\boldsymbol\psi_{\mathrm{ex}}(x)=(1,x,x^3,x^5)^{\mathsf T}$, with the constant followed by the state coordinate, as in Methods. Expanding the exact flow and its third and fifth powers gives
\begin{equation}
\begin{aligned}
	\boldsymbol\psi_{\mathrm{ex}}(\Phi_{T_s}(x))^{\mathsf T}
	&=\boldsymbol\psi_{\mathrm{ex}}(x)^{\mathsf T}K_{\mathrm{ex}}+\mathcal O(x^7),\\
	K_{\mathrm{ex}}&=\begin{pmatrix}
		1&0&0&0\\
		0&1&0&0\\
		0&-T_s&1&0\\
		0&\frac{3}{2}T_s^2&-3T_s&1
	\end{pmatrix}.
\end{aligned}
	\label{eq:cubic-lifted-flow}
\end{equation}
This matrix acts on the retained Taylor coefficients of an expansion that is local in $x$ at a fixed sampling interval $T_s$.

Writing $N_{\mathrm{ex}}=K_{\mathrm{ex}}-I$, we have $N_{\mathrm{ex}}^3=0$, so the generator matrix is obtained exactly as
\begin{equation}
\begin{aligned}
	L_{\mathrm{ex}}
	&=\frac{1}{T_s}\log K_{\mathrm{ex}}
	=\frac{1}{T_s}\left(N_{\mathrm{ex}}-\frac12N_{\mathrm{ex}}^2\right)\\
	&=\begin{pmatrix}
		0&0&0&0\\
		0&0&0&0\\
		0&-1&0&0\\
		0&0&-3&0
	\end{pmatrix}.
\end{aligned}
	\label{eq:cubic-generator}
\end{equation}
For this scalar example, the state selector is $E_x=\mathbf e_2$, where $\mathbf e_2$ is the second coordinate vector. The second column therefore gives $C_{\mathrm{full,ex}}=L_{\mathrm{ex}}\mathbf e_2=(0,0,-1,0)^{\mathsf T}$, yielding the continuous field $-x^3$ through degree five. In particular, the fifth-order coefficient cancels:
\begin{equation}
	\frac{1}{T_s}\left[\frac32T_s^2-\frac12(-3T_s)(-T_s)\right]=0.
	\label{eq:cubic-cancellation}
\end{equation}
The difference quotient retains the $x^5$ contribution, whereas the logarithm removes it through the second-order correction. Thus, $x^5$ participates in the finite-time representation without becoming an active term in the recovered law. The zero fourth column reflects the truncation: the true generator image of $x^5$ is $-5x^7$, outside the retained terms.

This calculation separates two roles for the same function: $x^5$ is needed to represent the retained finite-time evolution, yet its coefficient in the recovered law is zero (Fig.~\ref{fig:seek-story}c). For an unknown law, however, neither the useful observables nor their equation coefficients are supplied. Moreover, a matrix fitted to sampled data is generally a finite-dimensional projection rather than this Taylor representation, so that accurate propagation can coexist with a biased extracted field. SEEK therefore uses the equation recovered from each symbolic representation to guide both its selection and further construction (Fig.~\ref{fig:seek-story}d).

SEEK composes observables from the state coordinates, constants and mathematical operations into a vector $\boldsymbol\psi$ whose first entry is $1$, immediately followed by the state vector $\mathbf{x}$. Each adjacent state pair supplies the two endpoint observable vectors used to fit the finite-time matrix $K$, without estimating state derivatives or candidate time integrals. A numerically admissible matrix logarithm gives a generator estimate $L$, whose state-coordinate columns supply $C_{\mathrm{full}}=LE_x$, with $E_x=[\mathbf e_2,\ldots,\mathbf e_{d+1}]$. Sparsification and coefficient refitting then yield a candidate field
\begin{equation}
	\mathbf f_C(\mathbf x)=C^{\mathsf T}\boldsymbol\psi(\mathbf x).
	\label{eq:overview-field}
\end{equation}
Here $C$ denotes the current candidate's sparse coefficient matrix. Sparsity acts on this field rather than the whole operator. An auxiliary function can remain in $\boldsymbol\psi$ with a zero row in $C$, as the analytical calculation illustrates for $x^5$.

For each proposed representation, SEEK compares observed state increments with numerical quadrature of the recovered field. This equation-level loss, multistep operator propagation error and symbolic complexity determine which candidates enter the Pareto set and whether a challenger replaces the current model on common validation windows (Methods; Algorithm~\ref{alg:seek}). If the accepted model fails the search acceptance criteria, further expressions are constructed and assessed through the same reconstruction-and-evaluation cycle. The support of $C$ and the functions used to represent evolution are thus selected together, while remaining distinct.

Retained laws may then undergo integral and trajectory refinement. Integral regression re-estimates coefficients from observed increments independently of the matrix logarithm, and direct ODE fitting compares candidate-generated trajectories with observations~\cite{goyal2022runge}. These stages serve different purposes: endpoint regression proposes a field without candidate quadrature, integral constraints assess and calibrate that field, and ODE fitting tests the evolution it generates. These constraints remain approximate under sparse sampling~\cite{messenger2021weak} and are used to assess and calibrate a generator-proposed field, not to establish its structure or guarantee its exact recovery.

\subsection{Equation consistency guides representation selection and coefficient refinement}
\label{sec:representation_ablation}

\begin{figure}[!tbp]
\centering
\includegraphics[width=\linewidth]{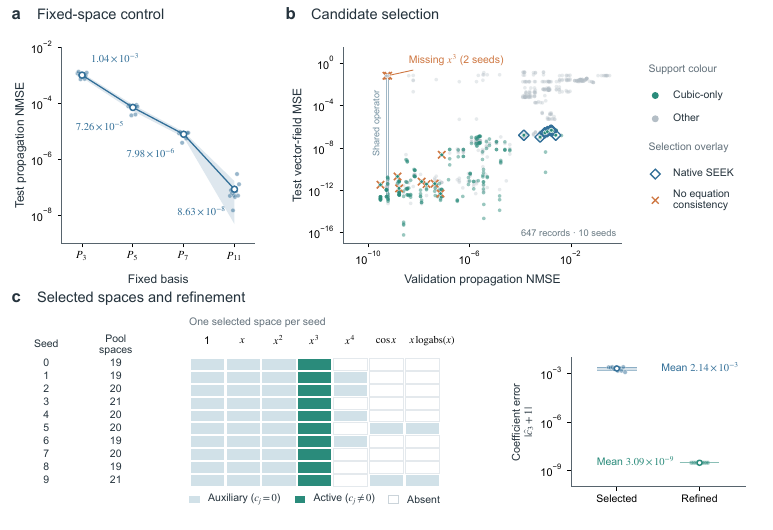}
\caption{\textbf{Auxiliary observables, structural selection and coefficient refinement.}
\textbf{a}, Mean full-horizon test propagation NMSE for four fixed bases $P_m=(1,x,x^3,\ldots,x^m)$, $m\in\{3,5,7,11\}$; each yielded cubic-only final support in all ten runs. Points represent seeds; shaded bands show the arithmetic mean $\pm$ one sample standard deviation.
\textbf{b}, Paired initial selections from the same candidate pools, each containing a cubic-only candidate. All 647 candidate records are shown; green and grey circles denote cubic-only and other support, respectively. Open blue diamonds and orange crosses overlay native SEEK selections and selections without equation consistency, respectively. Vertical lines link candidates sharing the same fitted operator within a seed.
\textbf{c}, Left, one selected space per seed with the number of spaces in its initial pool; light blue, green and white cells denote auxiliary, active and absent functions, respectively. $\mathrm{logabs}$ denotes the implemented regularized logarithm. Right, relative cubic-coefficient error before and after SEEK refinement, with correct support retained in all ten runs. Points represent seeds (refined values coincide); outlined circles and labelled values show arithmetic means; separate shaded bands show $\pm$ one sample standard deviation and collapse to a line when the standard deviation is zero. Detailed errors and stage records appear in Supplementary Note~11.}
\label{fig:mechanism-evidence}
\end{figure}

We first tested whether observables can support finite-time propagation while
keeping zero coefficients in the recovered equation once the generator is
estimated from data. The comparison used the cubic system at $T_s=0.1$ with
fixed noise-free data and ten random seeds (Methods, Supplementary Note~11).
Raising the highest odd power retained in the observable space from 3 to 11
lowered the mean test propagation NMSE from $1.04\times10^{-3}$ to
$8.63\times10^{-8}$, yet all four fixed observable spaces returned a final
equation containing only $x^3$ in all ten runs
(Fig.~\ref{fig:mechanism-evidence}a). The added observables therefore
represented sampled evolution more faithfully without entering the recovered
law, precisely the auxiliary role identified in the analytical example.

Koopman reconstruction and sparsification placed a cubic-only candidate in
every seed's initial pool, and the same fitted and sparsified candidates were
then scored by two selection rules on identical pools. Native SEEK selection
combines equation consistency with multistep operator propagation error and
symbolic complexity, whereas the rule without equation-consistency feedback
retains only the latter two objectives and accepts a challenger only when its
propagation-and-complexity score decreases strictly. At this initial selection step, the former selected the correct active support (the set of nonzero equation terms) in 10/10 seeds, compared with 8/10 for the latter (Fig.~\ref{fig:mechanism-evidence}b). The two failures both selected constant
equations that omitted $x^3$, cases in which the constant and cubic-only
candidates shared the same operator propagation error within their observable
spaces even though they described different instantaneous dynamics. Propagation
and complexity alone therefore did not reliably select the correct field, and
agreement with the observed state increments instead identified the correct
generator-based candidate.

The laws selected by native SEEK then entered the integral and trajectory refinement stages introduced above. Refinement lowered the mean relative error of the cubic
coefficient from $2.14\times10^{-3}$ in the selected equations to
$3.09\times10^{-9}$ in the final laws
(Fig.~\ref{fig:mechanism-evidence}c), while the correct cubic-only active
support was already present in all ten selected equations and remained
unchanged throughout. The three experiments together illustrate the successive
stages of the method. Koopman reconstruction and sparsification first supply
the generator-based candidates, equation consistency then guides
representation selection by recognizing the correct equation structure even
when auxiliary observables are present, and integral and trajectory
refinement finally calibrate the retained coefficients here without altering
the selected structure.

The Duffing ablations further showed that final accuracy depended on both reconstruction and refinement. At $T_s=0.4$~s, replacing Koopman reconstruction with forward-difference fitting increased mean prediction MSE from $7.77\times10^{-12}$ to $2.26\times10^{-4}$; disabling weak-flow consistency refinement increased it to $0.703$ (ten finite runs per group; Supplementary Note~9). These results support the contributions of Koopman reconstruction and the combined refinement procedure to the reported accuracy. Further ablations of the selection criteria and sensitivity tests are reported in Supplementary Notes~9 and~10.

\subsection{Recovery of characteristic dynamics under sparse sampling}\label{sec:canonical}

\begin{figure}[!tbp]
\centering
\includegraphics[width=\linewidth,height=0.82\textheight,keepaspectratio]{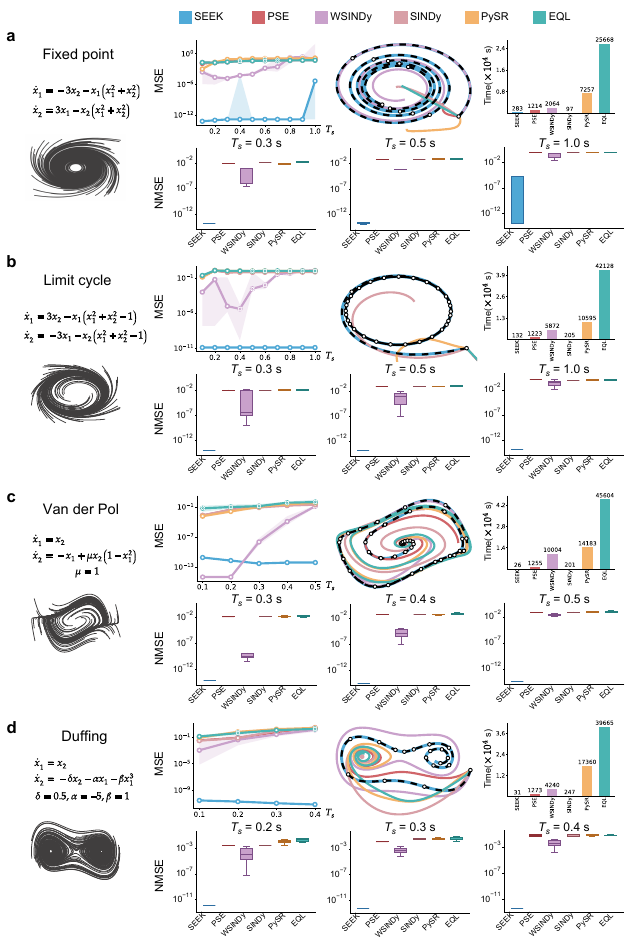}
\caption{\textbf{Recovery of canonical dynamics under sparse sampling.}
\textbf{a--d}, Fixed-point, limit-cycle, Van der Pol and Duffing systems, with 30 seeds per experiment. The left column shows governing equations and reference phase portraits. Upper rows show held-out rollout MSE, representative trajectories and median runtime; trajectory and runtime comparisons use the largest tested $T_s$. MSE lines and bands denote medians and 25th--75th percentiles over finite runs. Dashed black curves are reference trajectories, coloured curves are model rollouts and circles are sampled reference states. Lower rows show vector-field NMSE at three sampling intervals, comparing the recovered vector fields with the known reference fields. Boxes span the interquartile range, with median lines and whiskers extending to 1.5 times that range. Finite-run counts are given in Supplementary Tables~7--10.}
\label{numerical}
\end{figure}

We then tested whether the equations recovered by SEEK reproduce continuous-time dynamics as observations become more widely sparse. Four systems with known governing equations probe complementary behaviours: spiral relaxation towards a stable fixed point, convergence to a circular limit cycle, state-dependent damping in the Van der Pol oscillator and bistability in the Duffing oscillator (Fig.~\ref{numerical}a--d). Their largest tested sampling intervals were 1.0, 1.0, 0.5 and 0.4~s, respectively. The sampling choices and their relation to estimated reference periods are detailed in Supplementary Notes~3 and~5. Trajectory and sample counts were fixed, so increasing the interval also extended the observation horizon. Comparisons used PSE~\cite{ruan2025discovering}, WSINDy~\cite{messenger2021weak}, SINDy~\cite{brunton2016discovering}, EQL~\cite{sahoo2018learning} and PySR~\cite{cranmer2023interpretable} under the documented tuning protocols (Supplementary Note~4).

At the largest tested sampling intervals, SEEK reproduced the characteristic phase-plane evolution of all four systems (Fig.~\ref{numerical}a--d). Representative baseline deviations included failure to reproduce the spiral relaxation or reference limit-cycle orbit, distorted transient and orbit geometry in Van der Pol, and convergence to the opposite equilibrium in Duffing.

Quantitatively, SEEK maintained accurate trajectory predictions over most tested intervals, with all rollouts evaluated on held-out data using a common integration step of $0.01$~s. For Van der Pol at $T_s=0.5$~s, SEEK produced finite rollouts in 30 of 30 runs and WSINDy in 28 of 30. Over these finite runs, the median rollout MSE
was $7.490\times10^{-13}$ for SEEK and $0.139$ for WSINDy, which was
nonetheless the lowest-error baseline at that interval. In the fixed-point system, the median rollout MSE of SEEK rose at $T_s=1.0$~s but remained below the evaluated baselines. SEEK also had the lowest median vector-field NMSE at every displayed sampling interval, showing that the agreement in trajectories was accompanied by accurate recovery of the local vector field. Finite-run counts are reported in Supplementary Tables~7--10.

The accuracy gains were accompanied by competitive runtimes under the evaluated protocols. At the largest tested intervals, SEEK had the lowest observed median runtime for three systems, while SINDy was fastest for the fixed-point system. For Van der Pol, SEEK and SINDy took approximately 26 and 201~s, respectively. All runtimes measure complete pipelines end to end under the tuning space
and termination rule prescribed by each method's documented protocol,
reflecting the practical wall-clock cost of deploying every method in its
standard published configuration. Together, these results show that SEEK recovers characteristic continuous-time dynamics from sparse observations with low prediction error and competitive computational cost across the four tested systems.

\subsection{Recovery across structures and noise levels}\label{benchmarksection}

To assess recovery of governing equations across a broader range of nonlinear structures, we evaluated SEEK on MDBench, which contains 63 ODE systems with one to four state variables~\cite{bideh2026mdbench}. We used the benchmark's standard datasets and sampling protocol to compare with its supplied baseline results. Each system was assessed on clean data and on data corrupted by multiplicative Gaussian noise at signal-to-noise ratios of 40, 30, 20 and 10~dB. SEEK used a single fixed hyperparameter configuration across all 315 system--condition pairs. Comparisons used SINDy, ESINDy~\cite{fasel2022ensemble}, PySR, Operon~\cite{burlacu2020operon}, EQL, uDSR~\cite{landajuela2022unified}, ODEFormer~\cite{dascoli2024odeformer} and End2end~\cite{kamienny2022end} (Supplementary Note~6).

\begin{figure}[!tbp]
\centering
\includegraphics[width=0.97\linewidth]{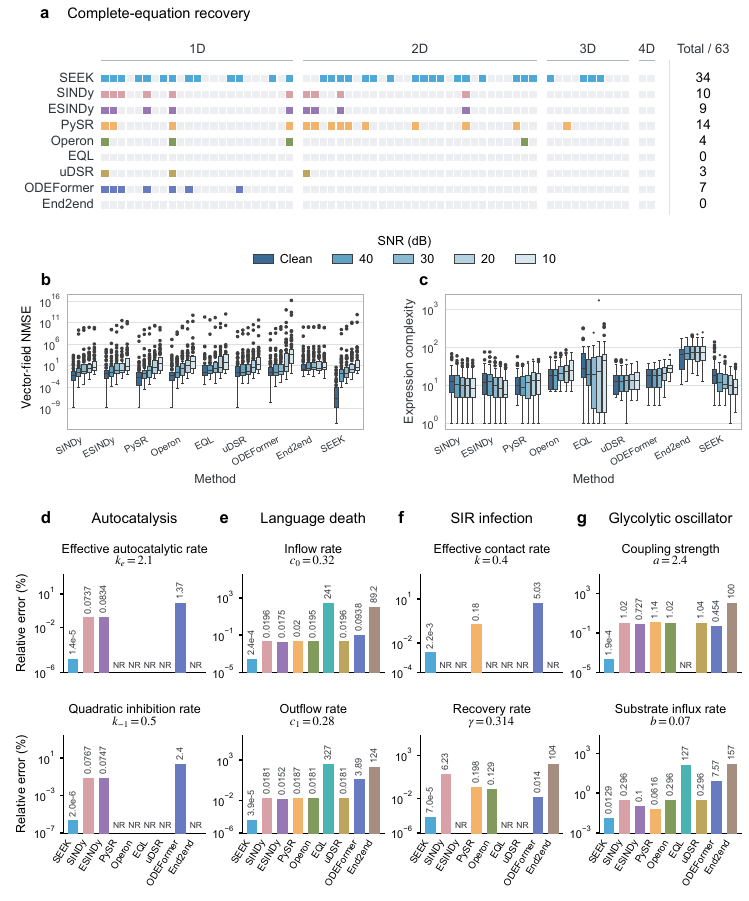}
\caption{\textbf{Complete-equation recovery, accuracy and parameter estimates on MDBench.}
\textbf{a}, Recovery on clean data. Columns represent the 63 systems, grouped by state dimension; coloured cells mark complete recovery and numbers at the end of each row give totals. Recovery requires correct support in every equation and all nonzero coefficients within 5\% of reference values. Method colours match d--g.
\textbf{b,c}, Vector-field NMSE and expression-tree complexity. Finite records number 63 for SEEK and 41--63 for baselines (Supplementary Note~6). Boxes show medians and interquartile ranges; whiskers extend to 1.5 times that range and points mark outliers.
\textbf{d--g}, Relative errors of eight parameters on clean data, $100|\hat\theta-\theta|/|\theta|$. For $k$ and $a$, two signed estimates are averaged and both must be extractable. NR denotes an unextractable coefficient.}
\label{fig:mdbench-performance}
\end{figure}

On clean data, SEEK recovered 34 of 63 complete systems, whereas PySR, the
strongest baseline under this criterion, recovered only 14 (Fig.~\ref{fig:mdbench-performance}a). Complete recovery requires the correct functional support in every equation and all nonzero coefficients within 5\% of their reference values (Supplementary Table~11).

This advantage was not confined to complete recovery, since SEEK also
attained a lower vector-field error. On clean data, median vector-field NMSE was $2.21\times10^{-7}$ for SEEK and $1.64\times10^{-2}$ for PySR, the lowest-error baseline. Median SEEK expression complexity was 18 on clean data and 9--12 under noise (Fig.~\ref{fig:mdbench-performance}b,c). Each median was calculated over the finite records available for that method. SEEK returned finite results on all 63 clean systems, whereas baseline coverage ranged from 41 to 63 systems depending on method and noise level, with one clean PySR result non-finite. Comparing the 62 systems with finite results from both methods gave median NMSEs of $1.99\times10^{-7}$ and $1.64\times10^{-2}$, respectively. Supplementary Note~6 reports coverage and paired comparisons on common systems.

Four illustrative systems connect equation coefficients to interpretable parameters: autocatalysis, language death, SIR infection and a glycolytic oscillator. On clean observations, all eight target parameters extracted from SEEK equations had relative errors below 0.013\%, lower than each baseline's extractable estimate (Fig.~\ref{fig:mdbench-performance}d--g).

These comparisons support accurate recovery of analytical equations across diverse nonlinear structures on clean data: SEEK recovered more complete systems than baselines and estimated all eight assessed parameters more accurately than the extractable baseline estimates. Performance degraded as measurement noise increased. SEEK had one of the two lowest median vector-field errors at 40--20~dB, but its absolute median NMSE exceeded one at 20~dB.

\subsection{Recovery of interpretable physical quantities from experimental recordings}\label{realsection}

We next examined whether compact equations recovered from experimental recordings support physical-quantity estimation and prediction. Tests used pendulum motion~\cite{prokop2024biological}, wheel shimmy~\cite{yang2025modeling}, neuronal integration~\cite{allenSDK} and inverted-flag flapping~\cite{yang2025modeling}, each at three sampling intervals. Recordings were preprocessed offline before chronological splitting: the first 80\% of each processed trajectory supported fitting and selection, and the final 20\% supported rollout assessment on a fixed grid (Supplementary Note~7). Input states include reconstructed velocities or recovery coordinates, so these experiments assess identification from subsampled, preprocessed states.

\begin{figure}[!tbp]
\centering
\includegraphics[width=\linewidth,height=0.76\textheight,keepaspectratio]{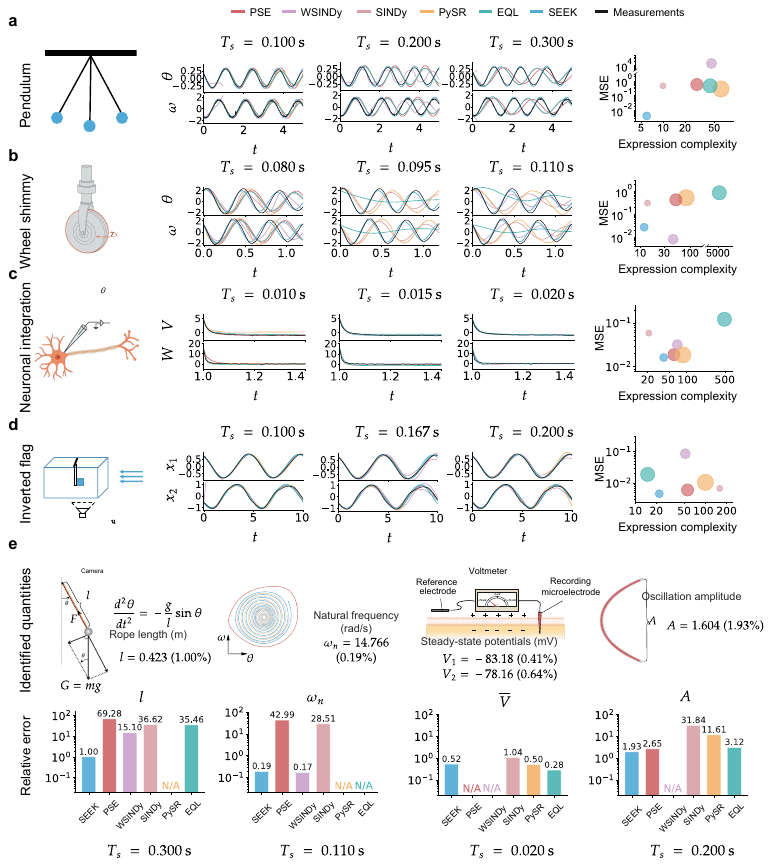}
\caption{\textbf{Prediction and physical-quantity estimation from preprocessed experimental recordings.}
\textbf{a--d}, Measured states (black) and model predictions at three sampling periods for the pendulum, wheel shimmy, neuronal integration and inverted flag. The first recorded trajectory is shown for each system. MSE uses the final 20\% of each preprocessed trajectory on a fixed evaluation grid. Circle size denotes the recorded runtime class.
\textbf{e}, Physical quantities at the largest selected interval. Schematics identify the quantities; lower panels report relative errors in effective rope length $l$, natural frequency $\omega_n$, steady-state membrane potential $\overline V$ and flag amplitude $A$. Neuronal error is averaged over two recordings. N/A indicates an invalid or incomplete physical-quantity estimate. Preprocessing and state reconstruction precede chronological splitting and identification, as described in Methods and Supplementary Note~7.}
\label{real}
\end{figure}

SEEK reproduced the oscillatory and relaxation responses across the tested sampling intervals (Fig.~\ref{real}a--d). In the representative traces, baseline deviations included phase drift and amplitude errors in the oscillatory systems and an overestimated late-time neuronal voltage in the PySR fit at $T_s=0.01$~s. SEEK achieved the lowest test MSE in 11 of 12 system--interval combinations while retaining compact equations. At the largest pendulum interval, MSE and expression complexity were $4.32\times10^{-3}$ and 6 for SEEK, compared with $2.84\times10^{-1}$ and 62 for PySR, the lowest-error baseline. At the largest wheel-shimmy interval, WSINDy had lower error, with complexity 46 versus 12 for SEEK, illustrating an accuracy--complexity trade-off. At the largest intervals, SEEK trained faster than PSE, PySR, EQL and WSINDy, but slower than SINDy (Supplementary Tables~12--15).

The explicit equations also connect these dynamical responses to physical quantities: effective pendulum length, wheel natural frequency, neuronal steady-state potential and flag oscillation amplitude. Across the three sampling intervals, relative errors for SEEK ranged from 0.19\% to 2.56\% (Fig.~\ref{real}e; Supplementary Table~16). SEEK gave the most accurate pendulum-length estimates at all intervals and flag-amplitude estimates at the two larger intervals. WSINDy estimated wheel frequency slightly more accurately, and EQL and PySR gave lower errors for neuronal steady-state potential, while SEEK returned valid estimates of all four quantities across the tested intervals. Thus, the recovered equations provide physical descriptions of the observed oscillation and relaxation regimes alongside accurate trajectory predictions.

\subsection{Extending prediction and symbolic approximation to higher-dimensional dynamics}

We first assessed how prediction accuracy and computational requirements change with state dimension using coupled power-system simulations. Systems with 3, 5, 7 and 10 synchronous machines have 6, 10, 14 and 20 states, comprising rotor angles and speed deviations~\cite{Anderson2003,Athay1979}. Trajectories start near power-flow equilibria. Each system was tested at $T_s=0.01$~s and at a larger interval: 0.1~s for three and ten machines, and 0.05~s for five and seven. The larger intervals correspond to approximately 0.92--1.19 times the estimated reference periods (Supplementary Note~3; Supplementary Table~4). Ten algorithm seeds were run on each fixed dataset and evaluated on two independent test trajectories, measuring fitting variability on those datasets (Supplementary Note~8.1).

\begin{figure}[!tbp]
\centering
\includegraphics[width=\linewidth,height=0.78\textheight,keepaspectratio]{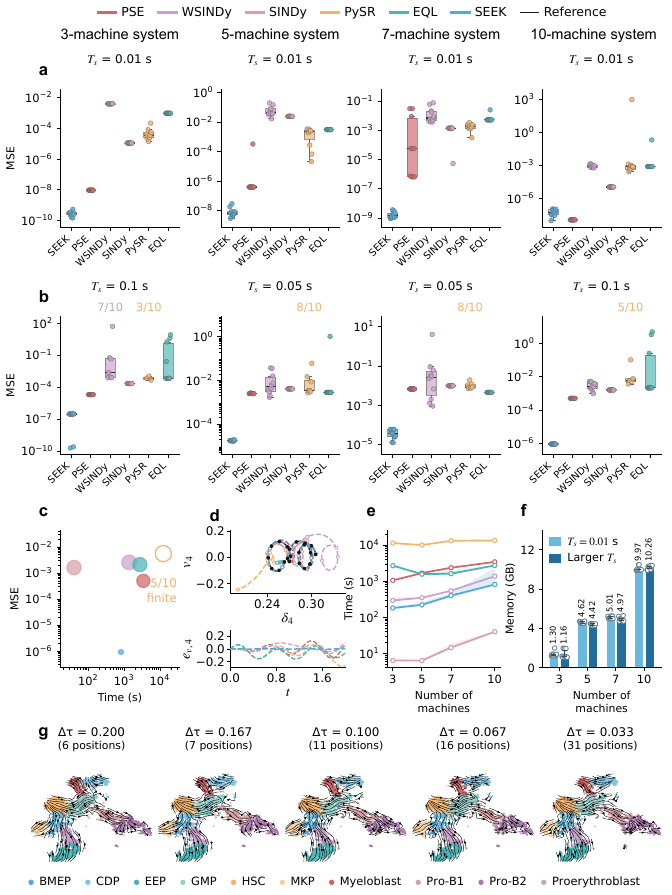}
\caption{\textbf{Coupled power-system prediction and HSPC surrogate approximation.}
\textbf{a,b}, Test MSE for four power systems at the indicated sampling periods. Boxes show finite-result medians and interquartile ranges, with 1.5-IQR whiskers; dots show individual fits. Counts $n/10$ identify groups with fewer than ten finite outcomes.
\textbf{c}, Accuracy--runtime comparison for ten machines at $T_s=0.1$~s. Centres show medians over fits with finite test MSE; radii encode temporal residual variance logarithmically. The hollow PySR circle summarizes five finite fits.
\textbf{d}, G4 phase portrait and same-time speed residual on the first test trajectory at that setting; black denotes the held-out reference.
\textbf{e}, Recorded runtimes at the larger sampling periods, with medians and interquartile ranges.
\textbf{f}, Sampled process-tree RSS peaks over complete SEEK execution, showing median peaks, interquartile ranges and individual fits.
\textbf{g}, UMAP projections of symbolic fields fitted to HSPC surrogate trajectories. Points are cells coloured by annotated cell type; black curves are streamlines. These panels assess internal surrogate consistency rather than independent biological validation.}
\label{fig:power_system}
\end{figure}

SEEK had the lowest median test MSE in seven of eight system--interval combinations and in all four larger-interval settings (Fig.~\ref{fig:power_system}a,b). In the sole exception, ten machines at $T_s=0.01$~s, SEEK and the leading method, PSE, both achieved MSEs on the order of $10^{-8}$, with runtimes of 4016 and 3440~s, respectively.

For ten machines at $T_s=0.1$~s, SEEK and SINDy occupied the observed accuracy--runtime Pareto frontier (Fig.~\ref{fig:power_system}c). SEEK took 809~s with MSE $9.30\times10^{-7}$, whereas SINDy took 39.7~s with MSE $1.62\times10^{-3}$: SEEK required about 20 times as long but reduced median error by approximately $1.7\times10^3$-fold. This difference was visible in the representative G4 trajectory: SINDy followed the oscillatory trend but departed from the reference phase portrait and had larger same-time rotor-speed residuals, whereas SEEK more closely reproduced the oscillation amplitude and path (Fig.~\ref{fig:power_system}d). PSE, which also searches over symbolic expressions, took 3414~s, about 4.2 times as long as SEEK, and had higher median MSE (Fig.~\ref{fig:power_system}b,e). SEEK therefore improved prediction accuracy over the faster sparse-regression fit while using less time than the alternative symbolic search in this setting.

Median sampled process-tree RSS peaks for SEEK ranged from 1.16 to 10.26~GB across the configured 6--20-state runs, reaching about 10~GB for ten machines (Fig.~\ref{fig:power_system}f; Supplementary Table~22). These measurements include the parent and descendant processes and provide empirical memory-demand estimates for the tested configurations.

As a complementary test at higher representation dimension, we fitted SEEK to a 50-dimensional neural-ODE surrogate of human hematopoietic stem and progenitor cell dynamics. Single-cell expression profiles~\cite{qin2021hematopoiesis} were represented by 50 principal components, and SpaTrack supplied stem-cell-rooted pseudotime~\cite{shen2025spatrack}. A neural ODE~\cite{Chen2018}, fitted with an optimal-transport objective, generated 51 trajectories at 31 pseudotime positions. SEEK used subsets of 31, 16, 11, 7 or 6 positions while the upstream representation and surrogate remained fixed (Supplementary Note~8.2). Projected symbolic fields retained broadly similar dominant directions across the tested sampling densities (Fig.~\ref{fig:power_system}g), with 80.2--81.1\% of evaluated directions pointing towards increasing pseudotime (Supplementary Table~23). This pattern shows that SEEK recovers the overall progression of hematopoietic development in high dimensions. Because pseudotime itself also guided construction of the surrogate, this agreement with pseudotime is best read as an internal consistency check of the symbolic surrogate approximation, and independent recovery of the underlying biological dynamics and longitudinal prediction of cells will require observations collected separately from surrogate fitting.

Together, the power-system and HSPC tests extend SEEK to accurate prediction of coupled dynamics and symbolic approximation in a 50-dimensional representation.

\section{Discussion}

SEEK addresses sparse-sampling equation discovery by separating the functions needed to represent finite-time evolution from the terms retained in the continuous-time law. It constructs symbolic representations of finite-time evolution, extracts candidate equations from their Koopman generators and uses the consistency of those equations with observed state changes to guide representation selection and further refinement. Auxiliary observables can improve the representation of evolution without entering the final equation. This feedback between symbolic construction and equation assessment allows SEEK to search for interpretable laws without a prescribed problem-specific function library, while integral and trajectory fitting refine the retained structures and coefficients.

The experiments provide complementary evidence for this design. On canonical systems, SEEK retained characteristic phase-plane behaviour and low prediction error as sampling intervals increased, with competitive runtimes. On MDBench, it recovered more complete systems than PySR on clean data and accurately estimated parameters across diverse nonlinear structures. Experimental recordings showed that compact recovered equations could reproduce oscillatory and relaxation responses and yield meaningful physical quantities. Coupled power-system tests extended accurate prediction to 20 states, with an explicit trade-off between accuracy and computational cost. The HSPC application further showed that symbolic fields fitted in 50 dimensions retained similar dominant projected directions as fewer surrogate observations were supplied.

Several limitations remain. Firstly, SEEK remains subject to the information available in the observations. Excessively large sampling intervals may prevent unique identification of the underlying continuous-time system. Under this condition, distinct laws that generate the same sampled flow map cannot be distinguished. Restricted state coverage can leave alternative expressions difficult to distinguish. Secondly, even when the observations are informative, finite-dimensional projection, matrix-logarithm estimation, sparsification and numerical quadrature can introduce structural or coefficient errors. Besides, the quantitative evidence is largely recovery on systems with a
known reference law, so open-ended discovery on systems for which no
reference equation is supplied is not independently established here and
remains an open direction. Strong measurement noise further obscures differences between candidate laws, as observed on MDBench. Search time and memory constrain expansion of the observable representation. Although SEEK achieves low vector-field errors for chaotic systems on clean MDBench data, continuous spectral components can hinder compact finite-dimensional Koopman representations~\cite{mezic2020spectrum}. Accurate identification of such systems under sparse sampling therefore requires further systematic assessment.

These limits motivate extensions that improve the information available for equation selection. Suitably chosen sampling intervals and physical constraints, such as conservation laws and dimensional consistency, could restrict compatible continuous-time laws. Using the recovered equations to prioritize new observables and reuse existing expressions could also reduce computational demands. Uncertainty-aware model selection and noise-adaptive refinement may further improve the distinction between competing equations under strongly corrupted observations, extending interpretable equation discovery to complex dynamical systems from sparse samples.

\section{Methods}

\subsection{Dynamical model and symbolic representation}
\label{sec:m2-representation}

We consider an autonomous system $\dot{\mathbf x}=\mathbf f(\mathbf x)$ with a well-defined flow in a $d$-dimensional state space. The observations are $\mathbf y_{a,k}=\mathbf x_a(kT_s)+\boldsymbol\eta_{a,k}$, where $T_s$ is the common sampling period, $a$ indexes trajectories and $\boldsymbol\eta_{a,k}$ denotes observation error. All state coordinates are assumed to be measured or reconstructed before identification. SEEK uses these supplied states without numerical state derivatives as fitting targets.

A candidate vector field is represented as
\begin{equation}
    \mathbf f_{C,\boldsymbol\theta}(\mathbf x)
    =C^{\mathsf T}\boldsymbol\psi(\mathbf x;\boldsymbol\theta),
    \qquad C\in\mathbb R^{p\times d},\qquad
    \boldsymbol\psi=(1,x_1,\ldots,x_d,\psi_{d+2},\ldots,\psi_p)^{\mathsf T}.
    \label{eq:m2-field}
\end{equation}
Here, $\boldsymbol\psi$ is the observable dictionary, $\boldsymbol\theta$ contains constants internal to its expressions, and $S_j=\{i:C_{ij}\ne0\}$ is the active support of equation $j$. We write $\mathbf f_C$ when the internal constants are fixed. The dictionary supports finite-time evolution approximation, whereas the nonzero entries of $C$ specify the recovered equation. An observable may therefore contribute to the former while having a zero coefficient in every component of the latter.

Expressions are stored in a directed acyclic graph (DAG), with structurally identical subexpressions sharing a node. Unary operations comprise identity, square, cube, sine, cosine, hyperbolic tangent, absolute value, exponential, logarithm of absolute value and square root of absolute value. Binary operations comprise addition, multiplication and division; signed constants allow subtraction. Numerical safeguards modify division and absolute-value-based functions near zero and bound the inputs to rapidly growing functions such as the exponential (Supplementary Remark~2.9). A selected expression is a dictionary entry; an intermediate graph node is not a separate equation term unless selected. Supplementary Note~1 specifies the expression DAG, the arithmetic and exponential subgrammars (ASG and ESG), and vector-valued coefficient processing.

\subsection{Analytical illustration of structure bias and observable closure}
\label{sec:m2-analytical}

For equation~\eqref{eq:cubic-flow}, direct differentiation gives $\partial_t\Phi_t(x)=-[\Phi_t(x)]^3$ and $\Phi_0(x)=x$, including at $x=0$. The flow is exact for $t\ge0$. Equation~\eqref{eq:secant-bias} expands this flow about $x=0$ at fixed $T_s$, retaining terms through degree five. It does not take the limit $T_s\to0$. For $x(0)=1$ and $T_s=0.4$, the exact secant slope is $(1/\sqrt{1.8}-1)/0.4\simeq-0.637$, whereas the initial derivative is $-1$. All quantities in this example are dimensionless.

The matrix $K_{\mathrm{ex}}$ in equation~\eqref{eq:cubic-lifted-flow} represents composition with the flow on $\boldsymbol\psi_{\mathrm{ex}}=(1,x,x^3,x^5)^{\mathsf T}$ after discarding terms of degree seven and higher. The constant occupies the first coordinate and $x$ the second, consistently with equation~\eqref{eq:m2-field}. Its logarithm $L_{\mathrm{ex}}$ and coefficient column $C_{\mathrm{full,ex}}=L_{\mathrm{ex}}\mathbf e_2$ therefore use the same row-action convention and state selection as the fitted matrices below. The cancellation of the fifth-order coefficient is exact for this retained Taylor representation, not a guarantee for a matrix estimated from sampled data.

The distinction follows from observable closure. On polynomial observables, $\mathcal Lg=-x^3g'$ and $\mathcal Lx^{2k+1}=-(2k+1)x^{2k+3}$ for integers $k\ge0$. Repeated application to $x$ generates arbitrarily high odd powers, which are linearly independent on a state interval of nonzero length. Thus, no finite-dimensional polynomial space containing $x$ is invariant under this generator. In particular, the zero fourth column of $L_{\mathrm{ex}}$ reflects truncation of $\mathcal Lx^5=-5x^7$. This statement concerns polynomial observables and does not exclude other representations or useful finite approximations.

To examine a separate source of structure bias in integral fitting, write $x_+=\Phi_{T_s}(x)$ and $\Delta x=x_+-x$, and define the two-endpoint trapezoidal rule
\begin{equation}
    Q_{T_s}(g;x)=\frac{T_s}{2}\{g(x)+g(x_+)\}.
    \label{eq:toy-quadrature}
\end{equation}
For this quadrature analysis only, we hold $x$ fixed and expand as $T_s\to0$. For the true field $f(x)=-x^3$,
\begin{equation}
\begin{aligned}
    \Delta x
    &=-T_sx^3+\frac32T_s^2x^5-\frac52T_s^3x^7+\mathcal O(T_s^4),\\
    Q_{T_s}(f;x)
    &=-T_sx^3+\frac32T_s^2x^5-\frac{15}{4}T_s^3x^7+\mathcal O(T_s^4),\\
    \Delta x-Q_{T_s}(f;x)
    &=\frac54T_s^3x^7+\mathcal O(T_s^4).
\end{aligned}
\label{eq:toy-integral-bias}
\end{equation}
Since $x_+=x+\mathcal O(T_s)$, the alternative candidate
\begin{equation}
    g_{T_s}(x)=-x^3+\frac54T_s^2x^7
    \quad\hbox{satisfies}\quad
    \Delta x-Q_{T_s}(g_{T_s};x)=\mathcal O(T_s^4).
    \label{eq:toy-spurious-term}
\end{equation}
An extra term can therefore reduce the leading quadrature residual even with exact observations. This establishes a possible source of bias when both structure and coefficients are unknown.

\subsection{Koopman-based reconstruction of the vector field}
\label{sec:m2-koopman}

Let $\Phi_t$ denote the system flow. The Koopman operator advances a scalar observable $g$ by $\mathcal K_tg=g\circ\Phi_t$. For differentiable observables in the generator domain, $\mathcal Lg=\nabla g^{\mathsf T}\mathbf f$, and hence $\mathcal Lx_j=f_j$~\cite{mauroy2019koopman}. On an exactly invariant finite-dimensional observable space, the operator and generator matrices satisfy $K=\exp(T_sL)$. SEEK uses a fitted finite-dimensional approximation: projection onto a non-invariant dictionary and taking a logarithm need not commute, even with noiseless population data. The matrix logarithm consequently supplies a candidate vector field for subsequent assessment and refinement.

For each adjacent fitting pair, row $n$ of $F_0$ is $\boldsymbol\psi(\mathbf y_{a,k})^{\mathsf T}$ and the corresponding row of $F_1$ is $\boldsymbol\psi(\mathbf y_{a,k+1})^{\mathsf T}$; $n$ indexes all stacked pairs. Let $D_0$ and $D_1$ be diagonal matrices of the respective column root-mean-square (RMS) values. Negligible scales are replaced by one. The row-action approximation $F_0K\simeq F_1$ is fitted by
\begin{equation}
    \widetilde K=\underset{Z}{\operatorname{argmin}}\,
    \|F_0D_0^{-1}Z-F_1D_1^{-1}\|_F^2+\lambda\|Z\|_F^2,
    \qquad K_{\mathrm{ridge}}=D_0^{-1}\widetilde K D_1,
    \label{eq:m2-kfit}
\end{equation}
with default $\lambda=10^{-10}$. After this regression, the constant column is replaced by $\mathbf e_1$:
\[
K=K_{\mathrm{ridge}}+(\mathbf e_1-K_{\mathrm{ridge}}\mathbf e_1)\mathbf e_1^{\mathsf T},
\qquad K\mathbf e_1=\mathbf e_1.
\]
Here, $\mathbf e_i\in\mathbb R^p$ is the $i$th coordinate vector. This post-regression replacement agrees with the routine described in Supplementary Note~2 and leaves the fitted nonconstant columns unchanged. The logarithm is evaluated in a scaled basis and transformed back to the original dictionary:
\begin{equation}
    \overline K=D_0KD_0^{-1},\qquad
    L=D_0^{-1}\!\left[T_s^{-1}\log(\overline K)\right]D_0,
    \qquad C_{\mathrm{full}}=LE_x,
    \label{eq:m2-generator}
\end{equation}
where $E_x=[\mathbf e_2,\ldots,\mathbf e_{d+1}]$ selects the state coordinates. The implementation requires $\kappa_2(\overline K)\le10^7$. It first attempts a principal logarithm by eigendecomposition, then by a matrix-logarithm routine~\cite{al2012improved,al2013computing}; the relative imaginary-part tolerances are $10^{-10}$ and $10^{-9}$, respectively. If these fail, a real logarithm assembled from admissible eigenspaces is attempted. Every accepted result must reconstruct $\overline K$ with relative Frobenius error at most $10^{-8}$. A failed logarithm rejects that candidate representation. Supplementary Note~1 specifies the additional basis-conditioning checks.

Sparsification is applied to the reconstructed field. We regress the target $F_0C_{\mathrm{full}}$ on $F_0$ using column-scaled ridge fitting, yielding $C_{\mathrm{sp}}$. The contribution of term $i$ to equation $j$ is $q_{ij}=|(C_{\mathrm{sp}})_{ij}|\operatorname{RMS}((F_0)_{:,i})$. Terms with $q_{ij}<\tau_{\mathrm{rel}}\max_i q_{ij}$ are removed. Each equation is also restricted to at most $s_{\max}$ terms; if this limit is exceeded, terms are ranked by $q_{ij}/\sqrt{w_i}$, where $w_i$ measures operator complexity. Coefficients are then refitted on the selected support to approximate the generator-derived field, giving $C_K$. Defaults are $\tau_{\mathrm{rel}}=0.005$ and $s_{\max}=9$. The coefficient matrix $C$ in subsequent scoring denotes the current candidate, initially $C_K$ and later an accepted refined estimate. Sparsifying $C$ leaves auxiliary observables available for propagation through $K$.

\subsection{Dynamical evidence and model selection}
\label{sec:m2-selection}

Candidate representations are assessed through both the equations they yield and their observable propagation. For a validation window containing $N$ measurements, an integer lag $h$ spans time $hT_s$. Integral consistency is evaluated at $h\in\{1,2,4\}$ when $h<N$. For window $a$ and a valid starting index $k$, define $\boldsymbol\delta_{a,k}^{(h)}=\mathbf y_{a,k+h}-\mathbf y_{a,k}$, and let $Q_{a,k}^{(h)}(C)$ approximate the integral of $\mathbf f_C$ evaluated along the observed states. We use trapezoidal quadrature for $h=1$ and composite Simpson quadrature for $h=2,4$. These approximations retain discretization error when the trajectory between observations is unresolved.

Koopman propagation starts at the first observation and predicts every subsequent step without incorporating intermediate measurements: $\widehat{\mathbf y}_{a,h}=E_x^{\mathsf T}(K^h)^{\mathsf T}\boldsymbol\psi(\mathbf y_{a,0})$, for $h=1,\ldots,N-1$. The two errors are
\begin{equation}
    \begin{aligned}
    E_{\mathrm{int}}&=\frac{1}{d}\left\langle
    \left\|S_h^{-1}\!\left[Q_{a,k}^{(h)}(C)-\boldsymbol\delta_{a,k}^{(h)}\right]\right\|_2^2
    \right\rangle_{a,h,k},\\
    E_{\mathrm{prop}}&=\frac{1}{d}\left\langle
    \left\|P_h^{-1}(\widehat{\mathbf y}_{a,h}-\mathbf y_{a,h})\right\|_2^2
    \right\rangle_{a,h}.
    \end{aligned}
    \label{eq:m2-evidence}
\end{equation}
The diagonal entries of $S_h$ are coordinate-wise RMS increments pooled over windows and valid starts at lag $h$; those of $P_h$ are RMS states pooled over windows at prediction step $h$. Non-finite scales and scales no greater than the smallest positive normal floating-point number are replaced by one. The first average gives equal weight to windows and available lags, averaging over valid starts within each. The second averages over windows and prediction steps. Thus, $E_{\mathrm{int}}$ assesses the candidate field through approximate quadrature, whereas $E_{\mathrm{prop}}$ assesses the fitted operator. They use the same observations and are complementary diagnostics, not independent evidence or substitutes for integrating the candidate ODE.

Structural complexity is evaluated on the simplified equation:
\begin{equation}
    \mathcal C=|V|+N_C+\sum_{j=1}^{d}\max(|S_j|-1,0)
    +\sum_{i,j}\log(1+\rho_{ij}^{2}),\qquad
    \rho_{ij}=\frac{|C_{ij}|\operatorname{RMS}(\psi_i)}
    {\max\{\operatorname{RMS}(f_{C,j}),\epsilon_{\mathrm{scale}}\}}.
    \label{eq:m2-complexity}
\end{equation}
Here, $V$ contains distinct DAG nodes in the simplified equation, $N_C$ counts active coefficients, and $\epsilon_{\mathrm{scale}}$ prevents division by a vanishing scale. RMS values are evaluated on common reference states. Shared subexpressions are counted once, while their coefficient connections to different equations are counted separately.

Initial selection retains non-dominated candidates in $(E_{\mathrm{int}},E_{\mathrm{prop}},\mathcal C)$. With the default unit complexity weight, an initial reference model minimizes the description score
\begin{equation}
    J_{\mathrm{desc}}
    =n_{\mathrm{eff}}
    \log\!\bigl(\max\{E_{\mathrm{int}},\epsilon\}\bigr)
    +\mathcal C\log n_{\mathrm{eff}},
    \label{eq:m2-description}
\end{equation}
Here $\epsilon=64\varepsilon_{\mathrm{mach}}$. For initial selection, $n_{\mathrm{eff}}=\max\{2,d\max(c,\lceil u/(N-1)\rceil)\}$, where $c$ counts connected groups of windows sharing identical states and $u$ counts distinct adjacent transitions. Subsequent comparisons remove repeated transitions and sum autocorrelation-based effective counts of coordinate-wise second differences over the remaining contiguous runs, with a minimum of two. The initial-positive-pair estimator and duplicate-removal rules are specified in Supplementary Note~1.

Up to three distinct Pareto representatives are retained using this score and normalized distances from the ideal objective values. Under the default replacement rule, a challenger replaces the reference only if its description score does not increase on common validation data with the same $n_{\mathrm{eff}}$, its integral loss does not increase on any window, and that loss decreases strictly on at least one window. Among qualifying challengers, the lowest mean integral loss is preferred. This equation-level comparison guides representation selection before the separate trajectory-refinement stage.

\subsection{Adaptive construction of expressions}
\label{sec:m2-search}

Initial dictionaries contain the constant, state coordinates and bounded sets of coordinate products. New expressions are formed by applying unary operations, combining pairs of retained functions, and composing new parents with existing nodes; expressions sharing a parent can be proposed jointly. Screening uses normalized residuals of an affine one-step state predictor. Individual functions are ranked by residual correlation with a complexity penalty, while groups are assessed by the residual variance they explain together (Supplementary Note~1.6). Each promising dictionary undergoes Koopman reconstruction, vector-field sparsification and the evidence comparison above. The search therefore evaluates an added observable through both its propagation role and the equation recovered from the resulting dictionary.

Construction proceeds through combinations with adjustable constants, compositions of existing expressions and groups with deeper nesting. An initial fixed-support trajectory refinement may precede further construction when the selected support passes the configured structural and short-rollout checks. Later construction stages are invoked only if the corresponding numerical acceptance tests remain unsatisfied. The default general-composition procedure permits four rounds. Subsequent rounds retain up to 24 new expressions for further expansion and use at most 16 existing expressions as binary-operation partners. Selected models may also undergo structural and parameter refinement. Expansion is skipped when the relevant numerical criteria are satisfied and stops at the stage-specific construction limits. The internal and exported integral-loss check uses $\sqrt{\varepsilon_{\mathrm{mach}}}$; additional structural and multihorizon tests can govern early stopping. Catalog limits, conditional branches and tolerances are listed in Supplementary Note~1.

The acceptance checks include integral consistency of both the internal model and its final symbolic equations. These checks determine search and stopping decisions within the prescribed budget.

\begin{algorithm}[!htbp]
\caption{SEEK: equation-informed symbolic representation search}
\label{alg:seek}

\small
\textbf{Inputs:} observed trajectories, sampling period $T_s$, expression grammar, fitting/validation partition and configured search limits.\\[4pt]
\textbf{Output:} an accepted symbolic field $\mathbf f_C=C^{\mathsf T}\boldsymbol\psi$ with fixed internal constants.
\medskip
\begin{tabularx}{\linewidth}{@{}r>{\raggedright\arraybackslash}X@{}}
\toprule
1 & Initialize dictionaries with the constant, state coordinates and bounded coordinate products. Store shared expressions in a DAG.\\[4pt]
2 & For each proposed dictionary, evaluate $F_0,F_1$ at the observed endpoints and fit $K$ by equation~\eqref{eq:m2-kfit}, including the constant-column replacement.\\[4pt]
3 & For numerically admissible logarithms, compute $L$ and $C_{\mathrm{full}}=LE_x$ using equation~\eqref{eq:m2-generator}.\\[4pt]
4 & Regress the generator-derived field, remove small contributions and refit on the selected supports: $C_{\mathrm{full}}\to C_{\mathrm{sp}}\to C_K$. Initialize the candidate $C=C_K$.\\[4pt]
5 & Compute $E_{\mathrm{int}},E_{\mathrm{prop}}$ and $\mathcal C$ on the prescribed data. Retain Pareto representatives and compare challengers with the reference on common validation windows.\\[4pt]
6 & Test the selected model against the stage-specific acceptance rules. When eligible, attempt an initial fixed-support trajectory refit before expansion. If unresolved, construct further expressions and repeat steps 2--5; integral or parameter refinement can also occur within these conditional stages.\\[4pt]
7 & When enabled, refit coefficients using the integrated design to obtain $C_{\mathrm{weak}}$. If that fit is rank-deficient or non-finite, keep the incoming coefficients. Evaluate structural or internal-constant changes through the stated validation comparisons.\\[4pt]
8 & When warranted, fit shared equation coefficients and block initial states by equation~\eqref{eq:m2-flow}, giving $C_{\mathrm{flow}}$. Score held-out blocks with coefficients fixed.\\[4pt]
9 & Apply rotating block comparisons as specified in Methods. Fold means $C_{\mathrm{rot}}$ may initialize further fitting; validation uses the individual fold estimates. Accept an update only under the prescribed comparison rules; otherwise retain the incoming model.\\[4pt]
10 & For an accepted structure, conditionally refit on all eligible discovery blocks and export the accepted coefficients. External test trajectories do not enter these updates.\\
\bottomrule
\end{tabularx}
\medskip
This outline describes the operations and their dependencies, not an unconditional sequence of ten stages. Refinement can precede or occur within further construction, and resolved candidates can skip later stages. Supplementary Note~1 records the implementation order and gates.
\end{algorithm}

\subsection{Scope of approximation and identification bounds}
\label{sec:approximation-scope}

Supplementary Note~2 establishes approximation and model-selection cost bounds for the ASG and ESG, together with conditional identification-error bounds, including low-dimensional components and coefficient processing (Supplementary Table~2). The ASG constructions use polynomials and require addition and multiplication. The ESG constructions use normalized exponential weights and additionally require exponential and division operations. Before coefficient processing, the respective approximation-error bounds scale as $n^{-\alpha/2}$ and $n^{-\alpha}$, where $n$ is construction resolution and $0<\alpha\le1$ is the H\"older exponent (Supplementary Theorems~2.2 and~2.6).

The analysis distinguishes approximation before and after coefficient processing and treats the data-dependent coefficient penalty separately. Under the stated observation and quadrature controls and a full-rank joint validation design, the final vector-field error is bounded by a term proportional to the square root of the attained mean-squared validation residual, plus approximation, observation, quadrature and coefficient-processing errors. The proportionality factor depends on the conditioning of the joint validation design (Supplementary Theorem~2.31). Coefficient deletion and numerical operator safeguards may introduce additional errors. This residual-to-error control is conditional on the stated assumptions and does not remove logarithm-branch ambiguity.

\subsection{Integral and trajectory-based refinement}
\label{sec:m2-refinement}

\paragraph*{Integral estimation and structural changes.}
For a fixed dictionary and supports $S_j$, coefficients are refitted directly from observed increments without recomputing the matrix logarithm. Let $\mathcal I_{\mathrm{fit}}$ and $\mathcal I_{\mathrm{val}}$ denote the trajectories or windows used for fitting and validation. Even lags $h=2,4,\ldots$ are used up to the prescribed maximum, retaining only intervals contained in a fitting trajectory. Each interval $(a,k,h)$, with $a\in\mathcal I_{\mathrm{fit}}$, contributes a row to the integrated design matrix $A$ and the increment matrix $\Delta X$:
\begin{equation}
    A_{(a,k,h),i}
    =\frac{T_s}{3}\sum_{\ell=0}^{h}
    w_{\ell}^{(h)}\psi_i(\mathbf y_{a,k+\ell}),
    \qquad
    (\Delta X)_{(a,k,h),j}
    =y_{a,k+h,j}-y_{a,k,j}.
    \label{eq:m2-integral-design}
\end{equation}
Here, $y_{a,k,j}$ denotes coordinate $j$ of $\mathbf y_{a,k}$. The composite Simpson weights are $w_0^{(h)}=w_h^{(h)}=1$, with interior weights $4$ for odd $\ell$ and $2$ for even $\ell$. For each equation,
\[
    \widehat{\mathbf c}_j
    =\underset{\mathbf c\in\mathbb R^{|S_j|}}{\operatorname{argmin}}
    \left\|A_{:,S_j}\mathbf c-(\Delta X)_{:,j}\right\|_2^2.
\]
The weak-integral coefficient estimate is $(C_{\mathrm{weak}})_{S_j,j}=\widehat{\mathbf c}_j$ when $A_{:,S_j}$ has full numerical column rank and the solution is finite. Otherwise, the incoming coefficients are retained. Coefficients outside $S_j$ remain zero.

Structural refinement considers removing small-contribution terms and refitting the remaining coefficients. New terms are screened by the unexplained state increments accounted for by their integrated contributions, after excluding components already represented by the active terms. For adjustable internal constants, local sensitivity and numerical rank tests identify effects on the observed vector field that cannot be reproduced by changing the outer coefficients alone. Distinguishable parameters are optimized, with outer coefficients refitted through the integral equations at each trial. Subject to model selection, the resulting coefficients are retained or used to initialize trajectory fitting.

\paragraph*{Trajectory fitting.}
Fitting trajectories are divided into complete, non-overlapping blocks of $H+1$ observations separated by $T_s$. Let $\mathbf y_{b,k}$ denote observation $k$ in block $b$, and let $\Phi_{C,t}(\mathbf z)$ be the flow of the candidate field $\mathbf f_C$ from $\mathbf z$. With internal constants fixed, all blocks share $C$, while each has a fitted initial state $\mathbf z_b$. For fixed supports $S_j$, we solve
\begin{equation}
    \min_{\substack{
        C,\mathbf z_1,\ldots,\mathbf z_B\\
        C_{ij}=0\ \text{for }i\notin S_j
    }}
    \sum_{b=1}^{B}\sum_{k=0}^{H}
    \left\|
        S_x^{-1}
        \left[
            \Phi_{C,kT_s}(\mathbf z_b)-\mathbf y_{b,k}
        \right]
    \right\|_2^2,
    \label{eq:m2-flow}
\end{equation}
where $B$ is the number of blocks and $S_x$ contains coordinate-wise standard deviations from the fitting data. Non-finite standard deviations or values at most $10^{-12}$ are replaced by one, including constant input coordinates. The same safeguard applies to standard-deviation scales in refinement scoring; operator and increment losses instead use the RMS rule above. The $k=0$ term penalizes departure of $\mathbf z_b$ from its initial observation, while subsequent states are generated by the ODE. Coefficients are initialized from the current model or $C_{\mathrm{weak}}$; the fitted estimate is denoted $C_{\mathrm{flow}}$.

Nonlinear least squares uses fourth-order Runge--Kutta integration and variational sensitivities with respect to the fitted parameters. With default maximum step $\Delta t_{\max}=0.02$ in the supplied time units, each sampling interval is divided into $n_s=\max\{1,\lceil T_s/\Delta t_{\max}\rceil\}$ steps. The primary block length is $H=\max\{2,\min(8,\lfloor32/n_s\rfloor)\}$, subject to data availability. These settings control integration resolution and fitting cost. When structural constraints relate coefficients, only independent coefficient parameters are optimized.

\paragraph*{Validation and final estimation.}
Refinement candidates are compared on held-out integral and trajectory residuals. In trajectory validation, coefficients fitted on the training blocks are fixed, while the initial state of each held-out block is optimized using equation~\eqref{eq:m2-flow}. Because this initial state uses the complete held-out block, the score measures trajectory agreement with adjusted initial conditions, rather than prediction initialized at the observed starting state.

Within each comparison, a BIC-type score balances normalized residuals and parameter count:
\begin{equation}
    J=n\log\!\bigl(\max\{E,\epsilon\}\bigr)+k_{\mathrm{par}}\log n,
    \label{eq:m2-refinement-score}
\end{equation}
where $E$ is the mean squared normalized residual, $n$ is the number of scalar residuals, and $k_{\mathrm{par}}$ counts active equation coefficients and estimated internal constants. For trajectory scoring, the count also includes the $Bd$ fitted initial-state parameters, and $n=B(H+1)d$. Thus, $k_{\mathrm{par}}$ differs from the dictionary dimension $p$. Integral residuals use coordinate standard deviations in the scoring data; trajectory residuals use the corresponding fitting-data scales.

Trajectory cross-validation uses up to five folds of non-overlapping blocks. In each fold, coefficients are estimated from the other folds by trajectory fitting or weak-integral regression, then fixed during validation. Validation mean squared errors are weighted by residual counts, and foldwise information scores are summed. The mean estimate $C_{\mathrm{rot}}=R^{-1}\sum_{r=1}^{R}C^{(r)}$, where $R$ is the number of folds, may initialize subsequent fitting; cross-validation is scored using the individual fold estimates. Integral-only cross-validation instead scores pooled integral residuals. Selected structural changes undergo additional comparisons across block lengths and checks with trajectories initialized at the observed starting states.

After a structure is accepted, equation~\eqref{eq:m2-flow} may be refitted on all eligible discovery blocks, using accepted estimates, including cross-validation and weak-integral estimates, as initializations. Accepted coefficients are exported directly. If refinement is skipped or rejected, the previously accepted coefficients are retained.

\subsection{Data and sampling protocols}
\label{sec:m2-data}

SEEK uses a fixed identification configuration within each experimental protocol, rather than dataset-specific hyperparameter tuning: canonical systems, MDBench, experimental recordings, coupled power systems and the HSPC surrogate. Data-partition and validation rules reflect the available trajectories; power systems and HSPC use separate fixed configurations. Supplementary Notes~4--8 report these settings, and Note~10 assesses local sensitivity to the principal controls.

Canonical tests use fixed-point, limit-cycle, Van der Pol and Duffing systems. Numerically integrated trajectories are sampled at increasing $T_s$ with a fixed number of measurements per trajectory, so observation duration increases with $T_s$. Equations, initial-condition regions and sample counts are given in Supplementary Note~5. MDBench provides 63 ODE systems with observations without added measurement noise or with multiplicative perturbations at signal-to-noise ratios of 40, 30, 20 and 10~dB~\cite{bideh2026mdbench}. At level $s$~dB, $\widetilde{\mathbf x}=(\mathbf 1+\boldsymbol\xi)\odot\mathbf x$, where the perturbations are independent with $\boldsymbol\xi\sim\mathcal N(\mathbf 0,10^{-s/10}I)$ and $\odot$ denotes componentwise multiplication.

Experimental states are constructed from pendulum tracking, flapping-flag motion, neuronal voltage recordings and steering-wheel relaxation. Kinematic coordinates are supplemented by estimated velocities. The neuronal state comprises smoothed voltage $V$, a reconstructed recovery coordinate $W$ and the prescribed current $I$ during constant-current intervals. Each preprocessed trajectory is split chronologically: the first $80\%$ is used for fitting and model selection and the final $20\%$ for prediction assessment (Supplementary Note~7).

Power-system tests use coupled rotor-angle and rotor-speed-deviation dynamics, retaining the damping term $-D_i v_i/(2H_i)$ in the simulated speed equation. Parameters, initial conditions, integration settings, sampling horizons and trajectory partitions are specified in Supplementary Note~8.1. Canonical and power-system data are partitioned by whole trajectories; MDBench uses its supplied chronological development/test protocol (Supplementary Notes~5, 6 and~8.1).

The biological example uses human hematopoietic stem and progenitor cell data (HRA000084)~\cite{qin2021hematopoiesis}, ordered by pseudotime~\cite{shen2025spatrack} and represented by 50 principal components. A neural ODE fitted to cell distributions generates 51 surrogate trajectories at 31 pseudotime points. Symbolic identification uses subsets of 6, 7, 11, 16 or 31 points. Supplementary Note~8.2 describes preprocessing and surrogate training. Projected fields are compared on their common valid UMAP grid; $P_{+}$ separately measures the fraction of valid locations where velocity has a positive dot product with the pseudotime gradient.

Reference sampling intervals for the canonical and power-system models are estimated from finely sampled, noise-free trajectories generated using the known equations (Supplementary Note~3). These dense trajectories serve only spectral characterization and are not supplied to symbolic identification.

\subsection{Evaluation and comparisons}
\label{sec:m2-evaluation}

For $N$ evaluation states, $\widehat{\mathbf x}_k$ denotes the trajectory generated by the identified ODE. We report trajectory error and, when the reference field is available, normalized vector-field error:
\begin{equation}
    \begin{aligned}
    \mathrm{MSE}&=\frac{1}{Nd}\sum_{k=1}^{N}\|\widehat{\mathbf x}_k-\mathbf x_k\|_2^2,\\
    \mathrm{NMSE}&=
    \frac{\sum_k\|\mathbf f_C(\mathbf x_k)-\mathbf f(\mathbf x_k)\|_2^2}
    {\sum_k\|\mathbf f(\mathbf x_k)\|_2^2+10^{-10}}.
    \end{aligned}
    \label{eq:m2-nmse}
\end{equation}
Errors are averaged across trajectories. Full recovery requires correct terms in every equation and relative errors no larger than $5\%$ for all nonzero coefficients, after algebraic canonicalization or inspection. Reported equation size counts expression-tree nodes across outputs, whereas search complexity uses the shared DAG. Non-finite rollouts or states exceeding the experiment-specific bound are assigned infinite error; the bound is $10^3$ in the canonical and ablation replay and the publication evaluation of experimental recordings. MDBench validity is read from the archived NMSE and complexity records.

Canonical comparisons use SINDy, WSINDy, PSE, PySR and EQL. MDBench uses its eight ODE baselines~\cite{bideh2026mdbench}.
Its audit enumerates all 2,835 expected method--system--condition entries, distinguishes absent records from non-finite metrics and compares methods on pairwise common systems. Supplementary Note~4 specifies libraries, tuning, metrics, failure handling, physical diagnostics and resources. Timing retains the documented method-specific budgets and execution scopes.

\subsection{Controlled comparisons of observable representations}
\label{sec:controlled_representation_protocol}

Both comparisons used exact trajectories of $\dot{x}=-x^3$ at $T_s=0.1$, with 15 observations per trajectory. Thirty trajectories were used for discovery and six independent trajectories for testing. These data were fixed across seeds 0--9; test trajectories were excluded from representation selection and refinement. The fixed-basis variants used $\boldsymbol\psi_m=(1,x,x^3,\ldots,x^m)^{\mathsf T}$ for $m\in\{3,5,7,11\}$, retaining the same operator fit, matrix logarithm, sparsification, weak-integral coefficient estimation and trajectory refinement as complete SEEK. Full-horizon test propagation applied the selected operator for all 14 transitions from each initial test state. Unsparsified generator proposals and final equations were recorded separately (Supplementary Note~11).

The feedback comparison was a paired offline re-selection experiment. Native SEEK generated the candidates with resource tier~1 and a validation fraction of 0.3. The first selection pool contained 44--86 candidate equations from 19--21 distinct observable spaces across seeds. The same fitted and sparsified candidates were evaluated by both rules: native SEEK selection, and a rule without equation-consistency feedback, using only the front $(E_{\mathrm{prop}},\mathcal C)$ and score $J_{\mathrm{prop}}=n_{\mathrm{eff}}\log(\max\{E_{\mathrm{prop}},\epsilon\})+\mathcal C\log n_{\mathrm{eff}}$. The alternative challenger comparison accepted a candidate only if this score decreased strictly. Candidate construction, expansion and stopping continued along the native SEEK path; the alternative selected candidate was recorded but was not returned to the discovery engine or independently refined.

We evaluated the recorded active-term lists at the first selection call. Correct support required $\{x^3\}$ alone; each other active function counted as a spurious term. Cubic-coefficient error was $|\widehat c_3+1|$, since the reference coefficient is $-1$. The stored operator-propagation metric used the discovery-validation trajectories. Raw and sparsified field MSEs were evaluated at the 90 states of the six independent test trajectories, and free ODE rollout NMSE used their initial states.
Native SEEK selected cubic-only equations at the first call in all ten runs and retained this support after refinement; all final candidates record fixed-support trajectory fitting. The mean relative cubic-coefficient error decreased from $2.14\times10^{-3}$ to $3.09\times10^{-9}$. The second recorded selection call contained three entries with the same equation already refined by native SEEK; it supplies a native final-stage snapshot, not an independent final-recovery comparison between the two selection rules. Supplementary Note~11 gives the per-seed results and stage definitions.

\subsection{Ablation and sensitivity protocols}
\label{sec:m2-ablation}

Supplementary Note~9 (Supplementary Figs.~5--8) tests reconstruction, weak-flow consistency refinement, Pareto objectives and multi-window validation. The ten-seed stage ablations, including Duffing at $T_s=0.4$~s, replace Koopman fitting with forward differences or disable weak-flow consistency refinement. In the archived ablation implementation, the latter switch jointly skips the initial fixed-support trajectory refit, affine-argument candidate refinement and the subsequent flow challenge that combines weak-integral and trajectory-based fitting and candidate comparisons. Koopman reconstruction and integral-loss-based candidate scoring remain active. Pareto ablations replace one objective by a constant, testing candidate ranking rather than disabling equation feedback throughout subsequent construction. Results reports the outcomes.

One-at-a-time sweeps assess eight hyperparameters (Supplementary Note~10; Supplementary Tables~24 and~25). Supplementary Figure~9 reports five-seed error responses under noise-free, $1\%$ and $5\%$ noise conditions, with Student-$t$ confidence intervals.

\section*{Data availability}
Data-generation and experimental protocols are described in Supplementary Notes~5--8. Experimental data sources are identified in Supplementary Note~7; the HSPC dataset is available under accession HRA000084~\cite{qin2021hematopoiesis}. The accompanying reproducibility manifest identifies processed-state files, chronological split rules, surrogate trajectories and the per-system records used for the figures.
\section*{Code availability}
The project repository is hosted at \url{https://github.com/kaixinzeng/SEEK} under the MIT License.
\section*{Funding}
This work is supported by the National Natural Science Foundation of China under Grant Nos. T2525012 and 62603284.
\section*{Competing interests}
The authors declare no competing interests.

\backmatter
\setlength{\bibsep}{0.8em}
\begingroup
\interlinepenalty=10000
\bibliography{sn-bibliography}
\endgroup
\end{document}